\documentclass[11pt,letterpaper]{article}
\usepackage[margin=1in]{geometry}
\usepackage[T1]{fontenc}
\usepackage{amsmath,amssymb,amsthm}
\usepackage{newtxtext,newtxmath}
\usepackage{bm}
\usepackage{graphicx,xcolor}
\usepackage{booktabs,multirow}
\usepackage{algorithm,algpseudocode}
\usepackage{rotating}
\usepackage{caption}
\usepackage{microtype}
\usepackage[authoryear,round]{natbib}
\usepackage[hidelinks]{hyperref}
\usepackage[capitalize,noabbrev]{cleveref}

\DeclareMathOperator*{\argmin}{arg\,min}

\newcommand{\dsh}[1]{#1}

\newcommand{\FIGURE}[3]{%
  \centering #1\par
  \caption{#2}%
  \if\relax\detokenize{#3}\relax\else
    \begin{minipage}{\linewidth}\small #3\end{minipage}%
  \fi}
\newcommand{\TABLE}[3]{%
  \centering\small
  \caption{#1}%
  #2\par
  \if\relax\detokenize{#3}\relax\else
    \vspace{4pt}\begin{minipage}{\linewidth}\footnotesize #3\end{minipage}%
  \fi}

\title{D-Mapper: A Diffusion-based Framework for Aligning Assignment and Optimization Spaces in Integer Program Solution Generation}
\author{%
  \textbf{Shuhan Du} \quad \textbf{Ruida Zhang} \quad \textbf{Yuan Jiang}\\
  \textbf{Junbo Tong} \quad \textbf{Wenhui Fan}\\[0.5em]
  \small Department of Automation, Tsinghua University\\[0.4em]
  \small\texttt{\{\href{mailto:dsh24@mails.tsinghua.edu.cn}{dsh24},
    \href{mailto:zhangrd23@mails.tsinghua.edu.cn}{zhangrd23},
    \href{mailto:jiangy24@mails.tsinghua.edu.cn}{jiangy24},
    \href{mailto:tjb21@mails.tsinghua.edu.cn}{tjb21}\}@mails.tsinghua.edu.cn}\\
  \small\href{mailto:fanwenhui@tsinghua.edu.cn}{\texttt{fanwenhui@tsinghua.edu.cn}}}
\date{}
\hypersetup{
  pdftitle={D-Mapper: A Diffusion-based Framework for Aligning Assignment and Optimization Spaces in Integer Program Solution Generation},
  pdfauthor={Shuhan Du, Ruida Zhang, Yuan Jiang, Junbo Tong, Wenhui Fan},
  pdfsubject={Preprint},
  pdfkeywords={Integer programs, Neural combinatorial optimization, Discrete diffusion}}

\begin{document}
\maketitle
\begin{abstract}
Integer programs (IPs) are fundamental to combinatorial optimization.
While machine learning offers a promising alternative to traditional heuristics, existing methods confront a critical challenge:
the \textit{inherent misalignment} between the learned \textit{assignment space} (characterized by distributional patterns of variable values) and the target \textit{optimization space} (defined by problem formulations).
To bridge this gap, we propose D-Mapper, a novel framework that effectively aligns these two spaces.
D-Mapper leverages discrete diffusion models to capture high-quality assignment patterns and subsequently injects optimization guidance into the iterative sampling process.
Crucially, a novel mapper module adaptively regulates this guidance, ensuring that optimization feedback is integrated without distorting the learned assignment structures or disrupting intrinsic diffusion dynamics.
Empirically, D-Mapper achieves an absolute reduction of 38.0\% (up to $75.3\%$) in the average optimality gap compared to baselines for complete solutions, and produces partial assignments yielding near-optimal solutions with gaps below 1.3\%.
Moreover, the mapper can serve as a model-agnostic module, enabling other learning-based approaches to obtain near-optimal solutions even from lower-quality predictions.
\end{abstract}
\noindent\textbf{Keywords:} Integer programs, Neural combinatorial optimization, Discrete diffusion

\section{Introduction}
\label{sec:introduction}

% IP is widely applied but also challenging
Integer programs (IPs) are a class of optimization problems in which some or all of the variables are restricted to take integer values~\citep{karp2009reducibility,wolsey2020integer}.
As a fundamental modeling technique for combinatorial optimization (CO) problems, IPs are widely applied across domains such as scheduling~\citep{bastos2019mixed,wang2020stochastic,liu2021novel}, routing~\citep{wikarek2019integer,neira2020new,xia2023joint}, and resource allocation~\citep{pan2022resource,nematian2023two}.
Despite their broad applicability, IPs are generally NP-hard and computationally demanding.
While significant effort has been devoted to developing solvers with optimality guarantees~\citep{gurobi,SCIPOptSuite10,cplex2211}, finding optimal solutions can still require exponential time~\citep{land2009automatic}.

Many real-world scenarios require repeatedly solving large collections of IP instances that share high-level structures but differ in specific parameters, often under strict time limits~\citep{gasse2019exact,nair2020solving}.
In such settings, invoking exact solvers from scratch for every instance is computationally prohibitive.
To achieve the fast inference required for online deployment, machine learning (ML) offers a compelling solution.
By learning from high-quality offline data, ML models can rapidly produce strong candidate solutions that are either used directly or employed as initial assignments to significantly accelerate solver convergence~\citep{Danna2005ExploringRI,Fischetti2003LocalB}.
Driven by this paradigm, a growing body of work explores data-driven approaches for IP solution generation~\citep{nair2020solving,hangnn,paulus2023learning,Ye2023GNNGBDTGuidedFO,huang2024contrastive,Ye2024LightMILPoptSL,zeng2024effective,liuapollo}.

\begin{figure}
     \FIGURE
    {\includegraphics[width=0.95\linewidth]{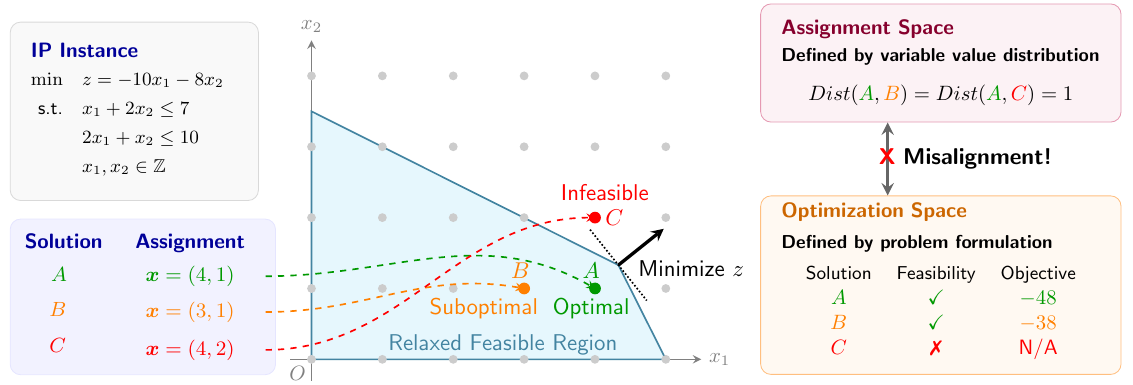}}
{An example of the assignment-optimization misalignment. \label{fig:teaser}}
{Despite having a Hamming distance of only 1 over variable assignments, the optimization performance exhibits extreme divergence: moving from solution $A$ to $B$ preserves feasibility but worsens the objective by $21\%$, while moving from $A$ to $C$ results in immediate infeasibility.}
\end{figure}

% misalignment
Despite the progress in learning-based IP solvers, a fundamental limitation remains: these methods operate primarily in an \textit{assignment space}, characterized by the distributional patterns of variable values.
However, valid IP solutions reside in an \textit{optimization space}, which is defined by strict constraints and objective functions of the problem formulation. 
These two spaces are inherently misaligned. 
As illustrated in \Cref{fig:teaser}, solutions that are proximate in variable assignments may diverge significantly in feasibility or optimality.
For many practical scenarios, high-quality IP solutions exhibit specific structural patterns.
These structures are fragile: even minor perturbations can break feasibility or severely degrade optimality~\citep{cook1986sensitivity,witzig2021computational}.
Therefore, while learned models can capture general assignment tendencies, they still struggle to satisfy strict optimization requirements. 
Directly sampling complete solutions from such models often yields outcomes that appear plausible in the assignment space but turn out to be infeasible in the optimization space~\citep{zeng2024effective}.
\dsh{Consequently, mainstream learning-based paradigms primarily generate partial assignments and rely on external solvers to solve the resulting subproblems and obtain final solutions~\citep{nair2020solving,hangnn}.}

% what do we do
In this paper, we propose D-Mapper, a novel learning-based framework that bridges the misalignment between the assignment space and the optimization space for generating high-quality IP solutions. 
We first leverage a discrete diffusion model~\citep{austin2021structured} to learn assignment patterns, effectively capturing multimodal solution distributions and implicit variable dependencies.
During inference, we introduce a simple yet effective mechanism to inject explicit solution-quality assessments as a guidance signal, refining sampling probabilities in real-time without the need for additional training.

However, relying excessively on guidance-induced local optimization information can obscure the global assignment patterns encoded by the diffusion model.
Furthermore, the probability shifts caused by the guidance signal can disrupt the inherent dynamics of the denoising process, potentially pushing the trajectory out of synchronization with the diffusion schedule.
To address these issues, we introduce a \textit{mapper} module designed to recalibrate the guided diffusion process.
This module dynamically tracks the impact of optimization guidance, ensuring that feedback is integrated while preserving essential assignment characteristics.
Functioning as a dual-domain controller, the mapper regulates the process both spatially and temporally.
Spatially, it employs masked denoising to adaptively select variables for update: permitting broad changes in early noisy stages to restore patterns, while restricting updates to local ranges in later stages to protect converged structures.
Temporally, it utilizes an adaptive step jump mechanism to monitor the sample's noise level; if the trajectory diverges from the original schedule, it dynamically adjusts the subsequent denoising progression to maintain valid dynamics.

% summarize results
Through these joint designs, our framework maintains the learned distribution while steering sampling toward high-quality outcomes, effectively aligning the assignment space and the optimization space.
\dsh{This also enables D-Mapper to achieve state-of-the-art performance in end-to-end IP solution generation.}
Empirical results demonstrate that D-Mapper produces complete solutions of significantly higher quality than other learning-based methods, achieving an absolute reduction of $38.0\%$ (up to $75.3\%$) in the average optimality gap.
\dsh{In the partial-assignment setting commonly adopted by existing methods, D-Mapper yields} nearly optimal solutions with gaps under $1.3\%$.
\dsh{Moreover, the mapper can serve as a robust, model-agnostic module, enabling other learning-based approaches to also obtain near-optimal solutions despite their lower-quality predictions.}
\section{Related Work}
\label{sec:related_works}

\subsection{Traditional Heuristics for IPs}
\label{subsec:rw_traditionalIP}

\dsh{Approaches to solving IPs can broadly be divided into exact and heuristic methods~\citep{zhang2023survey}.
Exact methods systematically explore the search space to establish optimality, whereas heuristics follow specific rules to seek feasible solutions quickly without guaranteeing optimality~\citep{land2009automatic,genova2011linear}.}
Traditional heuristics are generally categorized into constructive methods, which generate solutions directly from problem inputs~\citep{Berthold2006PrimalHF,eckstein2007pivot,Conforti2014IntegerP}, and improvement methods, which refine existing candidate solutions~\citep{Fischetti2003LocalB,Fischetti2005TheFP,Pisinger2018LargeNS}.

Within the constructive category, \textit{diving} heuristics play a vital role~\citep{Berthold2006PrimalHF}.
The core principle of diving is to iteratively fix subsets of variables and resolve the linear programming relaxation until a feasible solution is found or termination criteria are met.
Different diving algorithms mainly differ in their variable selection strategies.
\dsh{The resulting fixings narrow the search space, but inappropriate choices can exclude promising solutions or render the remaining subproblem infeasible~\citep{Berthold2006PrimalHF,witzig2020conflict}.}
Modern IP solvers incorporate diverse diving schemes to obtain high-quality feasible solutions early in the solving process~\citep{Lodi2013TheH,chmiela2021learning}.

\subsection{Learning-Based Solution Generation for IPs}
\label{subsec:rw_learnIP}

\dsh{Traditional heuristics rely on hand-crafted expert rules and extensive manual tuning to obtain desired outcomes~\citep{Berthold2014HeuristicAI,Bengio2018MachineLF}.
To automatically learn solution patterns, \citet{nair2020solving} drew inspiration from diving heuristics and proposed Neural Diving (ND).}
ND utilizes a conditionally independent model to approximate the distribution of pre-collected high-quality solutions.
\dsh{It predicts variable values, fixes a subset of variables accordingly, and then employs external solvers to solve the resulting smaller subproblems, thereby improving solving efficiency.
This paradigm was extended by Predict-and-Search (PS)~\citep{hangnn}, which shares the prediction backbone but searches within a trust region around predicted assignments instead of fixing variables to their predicted values.}
Subsequent studies have largely built upon these frameworks, \dsh{refining how assignments are predicted and used to guide solver search}~\citep{yoon2022confidence,paulus2023learning,huang2024contrastive,liuapollo}.

However, due to the misalignment between the learned assignment space and the target optimization space, these methods are generally incapable of producing feasible complete solutions end-to-end.
\dsh{Even when limited to generating partial assignments, delicate tuning is essential; otherwise, the resulting subproblems can fail to yield feasible final solutions.}

\subsection{Diffusion Models}
\label{subsec:rw_diffusion}

Diffusion models~\citep{sohl2015deep,ho2020denoising,song2020denoising} are a powerful class of generative methods that consist of a forward noising process and a learned reverse denoising process.
While originally developed for continuous domains, this framework has been effectively extended to discrete spaces through categorical noise~\citep{austin2021structured,hoogeboom2021argmax}, and further refined by simplified masked diffusion~\citep{shi2024simplified} or planning mechanisms~\citep{liuthink}.

\dsh{Diffusion models are renowned for their capacity to learn joint data distributions and capture complex multimodal patterns through iterative refinement.
They have demonstrated strong performance in content generation tasks~\citep{kim2022diffusionclip,li2022diffusion,singer2022make}} and are increasingly applied to combinatorial optimization~\citep{li2023t2t,sun2023difusco,ma2024efficient}.
Specifically for the IP context, \citet{zeng2024effective} pioneered the use of diffusion by mapping discrete variables into a continuous latent space.
However, since explicit constraints and objective values cannot be directly evaluated in this latent space, incorporating optimization feedback requires repeated projections to the discrete domain, a process that inherently introduces error and weakens the guidance signal.
\section{Preliminary}
\label{sec:preliminaries}

\subsection{Problem Statement}
\label{subsec:pre_defineIP}
We consider a linear IP formulation defined as 
\begin{equation}
    \label{eq:IP_def}
    \min_{\boldsymbol{x}} \quad \boldsymbol{c}^\top \boldsymbol{x}, \quad \text{s.t.} \quad \boldsymbol{A}\boldsymbol{x} \leq \boldsymbol{b}, \quad \boldsymbol{x} \in \mathbb{Z}^p \times \mathbb{R}^{n-p},
\end{equation}
where $\boldsymbol{c} \in \mathbb{R}^n$ denotes the objective coefficients, $\boldsymbol{A} \in \mathbb{R}^{m \times n}$ is the constraint matrix, and $\boldsymbol{b} \in \mathbb{R}^m$ represents the right-hand side vector.
In this work, we focus on the binary case (where $\boldsymbol{x} \in \{0,1\}^n$), which serves as a fundamental building block for modeling discrete decisions~\citep{Chakrabarty2002GridCF,Sandholm2002AlgorithmFO,AbdelBasset2020ABE}.
The framework can be extended to general integer variables by employing the binarization techniques introduced in~\citet{nair2020solving}.

\subsection{Graph Representation for IPs}
\label{subsec:pre_graphIP}

Following established literature~\citep{gasse2019exact,ding2020accelerating,paulus2022learning}, we represent the combinatorial structure of an IP instance as a tripartite graph $\mathcal{G} = (\mathcal{V}, \mathcal{E})$.
The node set $\mathcal{V}$ is partitioned into three disjoint subsets: variable nodes, constraint nodes, and a single objective node.
The edge set $\mathcal{E}$ connects variable nodes to both constraint nodes and the objective node, encoding the occurrence of variables within the constraints and the objective function.
This graph-structured formulation preserves the permutation invariance of the problem, enabling graph neural networks (GNNs)~\citep{Scarselli2009TheGN,Gilmer2017NeuralMP} to effectively capture complex structural dependencies and global topological features.

\subsection{Discrete Diffusion}
\label{subsec:pre_discrete_diffusion}
Diffusion models~\citep{sohl2015deep,ho2020denoising} are generative frameworks defined by two opposing Markov processes.
The forward process $q(\boldsymbol{x}_{1:T} \mid \boldsymbol{x}_0) = \prod_{t=1}^T q(\boldsymbol{x}_t \mid \boldsymbol{x}_{t-1})$ progressively corrupts the clean data $\boldsymbol{x}_0 \sim q(\boldsymbol{x}_0)$ into a sequence of increasingly noisy states $\boldsymbol{x}_{1:T}$, while the reverse process $p_\theta(\boldsymbol{x}_{0:T}) = p(\boldsymbol{x}_T) \prod_{t=1}^T p_\theta(\boldsymbol{x}_{t-1} \mid \boldsymbol{x}_t)$ reconstructs the data distribution by iteratively denoising a pure noise sample $\boldsymbol{x}_T \sim p(\boldsymbol{x}_T)$ via learned transitions $p_\theta(\boldsymbol{x}_{t-1} \mid \boldsymbol{x}_t)$.
While standard formulations operate in continuous domains, we adopt Discrete Denoising Diffusion Probabilistic Models (D3PMs)~\citep{austin2021structured} to handle the inherent discreteness of IP solutions via categorical noise.

\paragraph{Forward Process.}
Let $\mathbf{z}_t \in \{0, 1\}^{n \times K}$ denote the one-hot encoding of a discrete variable vector $\boldsymbol{x}_t$ (with $K=2$ in our case), the transition probability at step $t$ is defined as
\begin{equation}
\label{eq:denoiser_forward}
q(\mathbf{z}_t \mid \mathbf{z}_{t-1}) = \operatorname{Cat}(\mathbf{z}_t; \mathbf{p} = \mathbf{z}_{t-1}\mathbf{Q}_t),
\end{equation}
where $\operatorname{Cat}(\cdot)$ denotes a categorical distribution with probabilities given by a row-wise product $\mathbf{z}_{t-1}\mathbf{Q}_t$.
The transition matrix is defined as 
\begin{equation}
\label{eq:transition_matrix}
\mathbf{Q}_t = (1 - \beta_t)\mathbf{I} + (\beta_t/K) \mathbf{1}\mathbf{1}^\top, 
\end{equation}
where $\beta_t \in [0, 1]$.

Due to the Markov property, we can sample the noisy state $\mathbf{z}_t$ directly from the clean data $\mathbf{z}_0$ via the cumulative transition matrix $\bar{\mathbf{Q}}_t = \mathbf{Q}_1 \cdots \mathbf{Q}_t$:
\begin{equation}
\label{eq:denoiser_forward_x0}
q(\mathbf{z}_t \mid \mathbf{z}_0) = \operatorname{Cat}(\mathbf{z}_t; \mathbf{p} = \mathbf{z}_0\bar{\mathbf{Q}}_t).
\end{equation}
In the binary case, $\bar{\mathbf{Q}}_t$ is a doubly stochastic matrix parameterized by a cumulative corruption rate $\bar{\gamma}_t$, representing the probability that a variable flips its value.

\paragraph{Reverse Process.}
By Bayes’ theorem, the posterior at time $t-1$ is
\begin{equation}
\label{eq:denoiser_posterior}
\begin{aligned}
q(\mathbf{z}_{t-1} \mid \mathbf{z}_t, \mathbf{z}_0) =
\frac{
    q(\mathbf{z}_t \mid \mathbf{z}_{t-1}, \mathbf{z}_0)\,
    q(\mathbf{z}_{t-1} \mid \mathbf{z}_0)
}{
    q(\mathbf{z}_t \mid \mathbf{z}_0)
} =
\operatorname{Cat}\left(
\mathbf{z}_{t-1};\,
\mathbf{p} =
\frac{
\mathbf{z}_t \mathbf{Q}_t^\top
\odot
\mathbf{z}_0\bar{\mathbf{Q}}_{t-1}
}{
\mathbf{z}_0\bar{\mathbf{Q}}_t\,\mathbf{z}_t^\top
}
\right),
\end{aligned}
\end{equation}
where $\odot$ denotes element-wise multiplication.
Following D3PM, a denoiser model is trained to predict the probability distribution of the clean data $\mathbf{z}_0$ based on $\mathbf{z}_t$, denoted as $p_\theta(\mathbf{z}_0 \mid \mathbf{z}_t)$.
The model parameters $\theta$ are optimized by minimizing the cross-entropy loss between the predicted distribution and the ground-truth $\mathbf{z}_0$:
\begin{equation}
\label{eq:denoiser_loss}
\mathcal{L}(\theta) = \mathbb{E}_{q(\mathbf{z}_0)} \mathbb{E}_{q(\mathbf{z}_t \mid \mathbf{z}_0)} \left[-\log p_{\theta}(\mathbf{z}_0 \mid \mathbf{z}_t) \right].
\end{equation}
The reverse transition is then parameterized by
\begin{equation}
\label{eq:denoiser_reverse}
p_\theta(\mathbf{z}_{t-1} \mid \mathbf{z}_t) \propto \sum_{\tilde{\mathbf{z}}_0} q(\mathbf{z}_{t-1} \mid \mathbf{z}_t, \tilde{\mathbf{z}}_0) p_\theta(\tilde{\mathbf{z}}_0 \mid \mathbf{z}_t).
\end{equation}

This formulation naturally extends to conditional settings.
In this work, we train a model conditioned on the graph-structured IP instance $\mathcal{G}$.
While $\mathbf{z}$ denotes the one-hot encoding required for the matrix formalism, the remainder of this paper will use $\boldsymbol{x}$ to refer to the discrete assignments for notational simplicity, using $p_\theta(\boldsymbol{x}_{t-1} \mid \boldsymbol{x}_t, \mathcal{G})$ to denote the reverse transition.
\section{Methodology}
\label{sec:methodology}

% 现在是5页出头，整体写到5页半~6页其实也差不多了
% 这部分没有什么要大调的，就是顺一遍然后看哪里可以补充细节就补一补

\begin{figure}
   \FIGURE
    {\includegraphics[width=\linewidth]{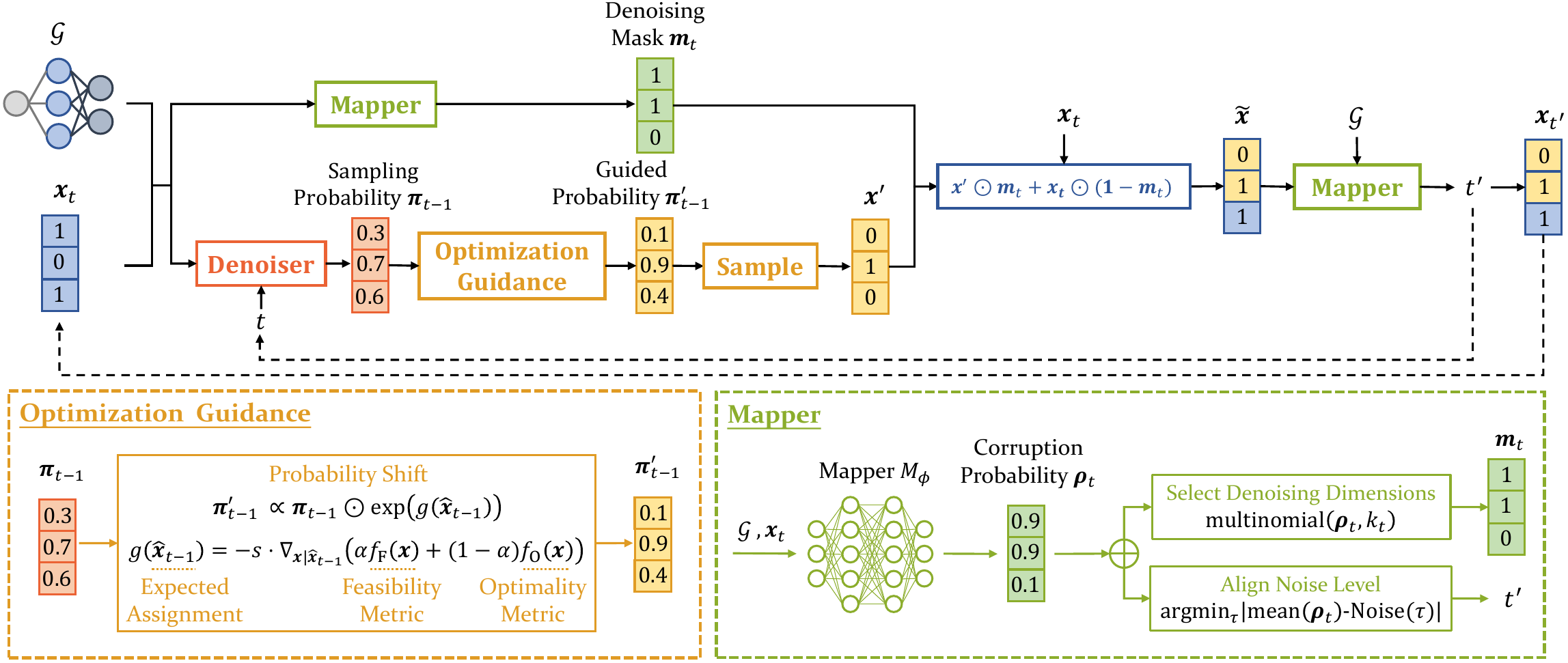}}
    {Overview of the D-Mapper framework.\label{fig:pipeline}}
    {Given an IP instance $\mathcal{G}$ and a noisy state $\boldsymbol{x}_t$, the \textit{denoiser} predicts initial sampling probability $\boldsymbol{\pi}_{t-1}$.
    This distribution is modulated by \textit{optimization guidance} (bottom left) via explicit feasibility and optimality metrics, yielding the guided probability $\boldsymbol{\pi}_{t-1}^{\prime}$.
    Simultaneously, the \textit{mapper} $M_{\phi}$ (bottom right) predicts corruption probability $\boldsymbol{\rho}_t$ to regulate the process.
    Based on this estimate, it determines both the number $k_t$ and locations of variables to update via a binary mask $\boldsymbol{m}_t$.
    A candidate $\boldsymbol{x}'$ is sampled from $\boldsymbol{\pi}_{t-1}^{\prime}$ and merged with the original state $\boldsymbol{x}_t$ via the mask to produce the updated state $\tilde{\boldsymbol{x}}$.
    Finally, the mapper estimates the noise level of $\tilde{\boldsymbol{x}}$ and determines the next timestep $t^\prime$ by aligning this estimate with the original noise schedule.
    }
\end{figure}

In this section, we introduce the framework of D-Mapper.
We adopt discrete diffusion as the generative backbone, leveraging its capacity to model complex distributions and capture multimodal assignment patterns.
Unlike continuous approximations, the discrete formulation operates directly in the native problem domain.
This structural advantage enables optimization guidance to act explicitly on variable assignments and allows its effects to be precisely monitored and regulated without the ambiguity of continuous-to-discrete projections.

To effectively align the learned assignment space with the target optimization space, we incorporate three tailored modifications into the standard denoising routine (illustrated in \Cref{fig:pipeline}).
First, to steer the generative trajectory toward high-quality solutions, we inject an explicit \textit{optimization guidance} signal into the original sampling probability (\Cref{subsec:meth_guide}).
To regulate the effects of this guidance, we introduce a \textit{mapper} module $M_\phi$ that acts as an adaptive controller.
Spatially, we employ a \textit{masked denoising} strategy to preserve learned global assignment patterns, where the mapper restricts updates specifically to the most corrupted dimensions (\Cref{subsec:meth_mask}).
Temporally, we design an \textit{adaptive step jump} mechanism to ensure synchronization with the intrinsic diffusion dynamics. 
By estimating the effective noise level of the guided sample via the mapper, we dynamically recalibrate the subsequent denoising step $t^\prime$ to match the noise schedule (\Cref{subsec:meth_jump}).
Training details are provided in \Cref{subsec:meth_training}.
The complete inference procedure is summarized in \Cref{alg:sample}.

\begin{algorithm}[tb]
  \caption{Inference Procedure of D-Mapper}
  \label{alg:sample}
  \vskip6pt
  \begin{algorithmic}
    \Require instance $\mathcal{G}$, diffusion steps $T$,
    stopping criteria $\epsilon_\rho$ and $\epsilon_\pi$
    
    \State sample
    $\boldsymbol{x}_T \sim
    \operatorname{Uniform}(\{0,1\}^n)$,
    $t \gets T$, and $i \gets 0$
    
    \While{$i \leq T$}
      \State \textbf{1. Optimization Guidance}
      
      \State get
      $p_\theta(
        \boldsymbol{x}_{t-1}
        \mid
        \boldsymbol{x}_t,
        \mathcal{G}
      )$
      \Comment{\textit{transition distribution}}
      
      \State extract $\boldsymbol{\pi}_{t-1}$ from $p_\theta$
      \Comment{\textit{marginal probability}}
      
      \State
      $\hat{\boldsymbol{x}}_{t-1}
      \gets
      \boldsymbol{\pi}_{t-1}$
      \Comment{\textit{expected assignment}}
      
      \State compute $g(\hat{\boldsymbol{x}}_{t-1})$
      \Comment{\textit{guidance signal}}
      
      \State
      $\boldsymbol{\pi}_{t-1}^{\prime}
      \gets
      \boldsymbol{\pi}_{t-1}
      \odot
      \exp\bigl(g(\hat{\boldsymbol{x}}_{t-1})\bigr)$
      \Comment{\textit{guided probability}}
      
      \Statex
      
      \State \textbf{2. Masked Denoising}
      
      \State get
      $\boldsymbol{\rho}_t
      =
      M_\phi(\boldsymbol{x}_t,\mathcal{G})$
      \Comment{\textit{corruption probability}}
      
      \State
      $k_t
      \gets
      \operatorname{round}\biggl(
        \sum_{j=1}^{n}\rho_{t,j}
      \biggr)$
      \Comment{\textit{update budget}}
      
      \State generate $\boldsymbol{m}_t$ according to
      $k_t$ and $\boldsymbol{\rho}_t$
      \Comment{\textit{binary mask}}
      
      \State sample
      $\boldsymbol{x}^{\prime}
      \sim
      \operatorname{Bernoulli}
      (\boldsymbol{\pi}_{t-1}^{\prime})$
      
      \State
      $\tilde{\boldsymbol{x}}
      \gets
      \boldsymbol{x}^{\prime}\odot\boldsymbol{m}_t
      +
      \boldsymbol{x}_t
      \odot
      (\boldsymbol{1}-\boldsymbol{m}_t)$
      \Comment{\textit{masked sample}}
      
      \Statex
      
      \State \textbf{3. Adaptive Step Jump}
      
      \State \textbf{if}
      $\forall j:\ 
      \rho_{t,j}<\epsilon_\rho
      \text{ or }
      \lvert
        \pi_{t-1,j}^{\prime}-x_{t,j}
      \rvert
      <\epsilon_\pi$
      \textbf{then break}
      
      \State get
      $\tilde{\boldsymbol{\rho}}
      =
      M_\phi(\tilde{\boldsymbol{x}},\mathcal{G})$
      
      \State
      $\eta
      \gets
      \frac{1}{n}
      \sum_{j=1}^{n}\tilde{\rho}_j$
      \Comment{\textit{noise level}}
      
      \State
      $t^{\prime}
      \gets
      \argmin_{\tau\in\{0,\ldots,T\}}
      \lvert
        \eta-\operatorname{Noise}(\tau)
      \rvert$
      \Comment{\textit{step index}}
      
      \State
      $t\gets t^{\prime}$,
      $\boldsymbol{x}_t\gets\tilde{\boldsymbol{x}}$
      
      \State $i\gets i+1$
    \EndWhile
    
    \State \Return $\boldsymbol{x}_t$
  \end{algorithmic}
\end{algorithm}

\subsection{Optimization Guidance}
\label{subsec:meth_guide}
To steer the generative process toward high-quality solutions, we incorporate optimization guidance by shifting the diffusion model’s sampling probability.
This shift is driven by an explicit assessment of solution quality, formulated as a differentiable function combining feasibility and optimality.

Given a candidate solution $\boldsymbol{x}$ and the IP formulation in \Cref{eq:IP_def}, we define the \textit{feasibility metric} $f_F(\boldsymbol{x})$ as the total magnitude of constraint violations:
\begin{equation}
    \label{eq:feas_guide}
    f_F(\boldsymbol{x}) := \sum_{i=1}^m \max((\boldsymbol{A}\boldsymbol{x} - \boldsymbol{b})_i, 0).
\end{equation}
Simultaneously, we measure the \textit{optimality metric} $f_O(\boldsymbol{x})$ using the objective value:
\begin{equation}
    \label{eq:opt_guide}
    f_O(\boldsymbol{x}) := \boldsymbol{c}^\top \boldsymbol{x}.
\end{equation}

To integrate these metrics into the sampling process, we employ a gradient-based guidance strategy. 
However, since the variable space is discrete, direct differentiation is not applicable.
We address this by computing the gradient with respect to the \textit{expected} assignment $\hat{\boldsymbol{x}}_{t-1}$. 
Given that $\boldsymbol{x}_{t-1}$ is binary, this expectation is equivalent to the predicted marginal probability of the active state:
\begin{equation}
    \label{eq:expected_x}
    \hat{\boldsymbol{x}}_{t-1} := \mathbb{E}_{p_\theta}[\boldsymbol{x}_{t-1} \mid \boldsymbol{x}_t] = \boldsymbol{\pi}_{t-1},
\end{equation}
where $\boldsymbol{\pi}_{t-1} \in [0,1]^n$ denotes the vector of predicted probabilities for $x=1$ (i.e., $\pi_{t-1,i} = p_\theta(x_{t-1,i}=1 \mid \boldsymbol{x}_t, \mathcal{G})$).

The guidance signal $g(\hat{\boldsymbol{x}}_{t-1})$ is defined as:
\begin{equation}
    \label{eq:full_guide}
    g(\hat{\boldsymbol{x}}_{t-1}) := -s \cdot \nabla_{\boldsymbol{x}|\hat{\boldsymbol{x}}_{t-1}} \big[ \alpha f_F(\boldsymbol{x}) + (1 - \alpha) f_O(\boldsymbol{x}) \big],
\end{equation}
where $\alpha \in [0,1]$ is a hyperparameter balancing the trade-off between feasibility and optimality, and $s \ge 0$ controls the overall guidance strength.

Finally, we inject this signal into the sampling process to bias the transition.
Specifically, instead of sampling from the original distribution $\mathrm{Bernoulli}(\boldsymbol{\pi}_{t-1})$, we sample $\boldsymbol{x}_{t-1} \sim \mathrm{Bernoulli}(\boldsymbol{\pi}^\prime_{t-1})$, where the guided probabilities are updated element-wise:
\begin{equation}
    \label{eq:new_posterior}
    \boldsymbol{\pi}_{t-1}^\prime \propto \boldsymbol{\pi}_{t-1} \odot \exp(g(\hat{\boldsymbol{x}}_{t-1})).
\end{equation}
This mechanism effectively shifts the probability mass, increasing the likelihood of sampling assignments that align with the optimization goals.

\subsection{Masked Denoising}
\label{subsec:meth_mask}

While optimization guidance directs the sampling process toward high-quality regions, excessive reliance on local gradients can disrupt global assignment patterns.
To effectively integrate optimization feedback without distorting the learned structure, we employ a masked denoising strategy. 
Functioning as a \textit{spatial controller}, this module prioritizes broad variable updates in early noisy stages to restore global patterns, while restricting updates to specific local ranges in later stages to protect converged partial solutions.

Specifically, drawing inspiration from the planned denoising paradigm~\citep{liuthink}, 
we utilize a learned mapper module $M_\phi$ that takes the current state $\boldsymbol{x}_t$ and the instance $\mathcal{G}$ as input to predict a vector of corruption probabilities $\boldsymbol{\rho}_t \in [0, 1]^n$:
\begin{equation}
    \boldsymbol{\rho}_t = M_\phi(\boldsymbol{x}_t, \mathcal{G}),
\end{equation}
where $\phi$ denotes the module's parameters. 
Each scalar component $\rho_{t,i}$ estimates the probability that the $i$-th variable is corrupted (i.e., differs from the clean solution $\boldsymbol{x}_0$).

To realize the coarse-to-fine adaptation described above, we compute a dynamic update budget $k_t$ by aggregating these corruption estimates:
\begin{equation}
\label{eq:denoise_num}
    k_t = \operatorname{round}\biggl(\sum_{i=1}^n \rho_{t,i}\biggr).
\end{equation}
This formulation naturally regulates the scope of change: as $\boldsymbol{x}_t$ converges and corruption estimates decrease over time, $k_t$ shrinks, automatically transitioning the process from global structure restoration to fine-grained refinement.

The updated state $\tilde{\boldsymbol{x}}$ is formed by applying the update only to active dimensions, while retaining $\boldsymbol{x}_t$ for frozen ones:
\begin{equation}
    \label{eq:mask_compose}
    \tilde{\boldsymbol{x}} = \boldsymbol{x}' \odot \boldsymbol{m}_t + \boldsymbol{x}_t \odot (\boldsymbol{1} - \boldsymbol{m}_t),
\end{equation}
where $\boldsymbol{x}' \sim \mathrm{Bernoulli}(\boldsymbol{\pi}^\prime_{t-1})$ is drawn from the guided distribution defined in \Cref{eq:new_posterior}.
By prioritizing variables with high corruption probabilities, this mechanism targets intrinsically noisy dimensions, thereby preserving the stability of the global assignment structure.

\subsection{Adaptive Step Jump}
\label{subsec:meth_jump}

While masked denoising regulates spatial updates, the injection of optimization guidance inevitably disrupts the \textit{temporal} dynamics of the diffusion process. 
To synchronize the sampling timeline with the actual solution quality, we introduce an adaptive step jump mechanism acting as a \textit{temporal controller}.
This module governs both the termination of the process and the scheduling of subsequent steps.

\paragraph{Early Stop.} 
Before scheduling the next iteration, we evaluate the stability of the state $\boldsymbol{x}_t$.
We consider the solution converged if every variable dimension $i$ satisfies at least one of two criteria: 
either the corruption probability is sufficiently low (i.e., $\rho_{t,i} < \epsilon_\rho$), 
or the predicted probability of a state change falls below the threshold (i.e., $\lvert \pi_{t-1,i}^{\prime} - x_{t,i} \rvert < \epsilon_\pi$).
If all dimensions meet this stability requirement, we terminate the denoising process immediately to avoid redundant computation.
In practice, this mechanism reduces the required iterations to approximately 1/10 of the original count (see runtime analysis in \Cref{section:exp-complete} for details).

\paragraph{Timeline Recalibration.}
If the process continues,
we recalibrate the timeline based on the noise level of the updated sample $\tilde{\boldsymbol{x}}$.
Let $\tilde{\boldsymbol{\rho}} = M_\phi(\tilde{\boldsymbol{x}}, \mathcal{G})$ denote the corruption probabilities of $\tilde{\boldsymbol{x}}$ predicted by the mapper.
We estimate the global noise level $\eta$ as:
\begin{equation}
    \label{eq:corrupt_level}
    \eta = \frac{1}{n} \sum_{i=1}^n \tilde{\rho}_i.
\end{equation}

We then identify the timestep $t^\prime$ in the original schedule that best corresponds to this estimated noise level $\eta$ by minimizing the discrepancy with the theoretical cumulative corruption rate $\bar{\gamma}_{\tau}$ (which parameterizes the cumulative transition matrix in \Cref{eq:denoiser_forward_x0}):
\begin{equation}
    \label{eq:adapt_time}
    t^\prime = \argmin_{\tau \in \{0,\ldots,T\}} \lvert \eta - \bar{\gamma}_{\tau} \rvert.
\end{equation}
The sampling process then jumps to step $t^\prime$ for the next iteration.
This mechanism effectively adapts to guidance-induced shifts: it accelerates inference by skipping redundant steps, while permitting the process to linger or backtrack when structural refinement is necessary.

\subsection{Training}
\label{subsec:meth_training}

The D-Mapper framework comprises two neural modules: a denoiser for iterative refinement and a mapper for estimating corruption probabilities.
Both modules share a GNN backbone to encode the topological dependencies of the IP instance $\mathcal{G}$, which consists of initial embedding layers followed by multiple message-passing layers.
The resulting embeddings are then processed by task-specific projection heads.
All these components are parameterized by multilayer perceptrons (MLPs).

The denoiser is trained following the discrete diffusion framework (\Cref{subsec:pre_discrete_diffusion}).
We utilize an offline solver~\citep{gurobi} to obtain high-quality solutions that serve as the ground-truth $\boldsymbol{x}_0$.
During training, we uniformly sample diffusion steps $t \sim \mathcal{U}(1, T)$ and sample noisy states $\boldsymbol{x}_t$ via the forward transition in \Cref{eq:denoiser_forward_x0}.
The model parameters are optimized by minimizing the loss function defined in \Cref{eq:denoiser_loss}.

The mapper is trained in a supervised manner to detect variable corruption.
Using the identical forward process employed for the denoiser, we generate noisy input states $\boldsymbol{x}_t$ from the ground truth $\boldsymbol{x}_0$.
We then construct a binary target vector $\boldsymbol{\ell}_t \in \{0, 1\}^n$ indicating which dimensions have been corrupted by the noise:
\begin{equation}
    \label{eq:mapper_label}
    \ell_{t,i} := \mathbb{I}(x_{t,i} \neq x_{0,i}),
\end{equation}
where $\mathbb{I}(\cdot)$ is the indicator function.
The objective is to minimize the binary cross-entropy loss between the predicted probabilities $\boldsymbol{\rho}_t = M_\phi(\boldsymbol{x}_t, \mathcal{G})$ and the target labels $\boldsymbol{\ell}_t$.
\section{Experiments}
\label{sec:experiments}

% setup可以扩写，把一些附录里的细节放上来，扩充到加上oberview两页左右

% results and discussion这块现在只有两页左右，扩到4页+，除了文字内容的扩充以外，考虑一下比如扩大到更多变量的实验结果/灵敏度的实验结果是否要放上（或者在apd里面加上）
% 分析partial的时候应该详细说一下到底怎么partial的，相关的参数设置可以放上来
% sample paper的写法里，对每个图每个表内容是什么怎么得到的又介绍了一遍，不像我们现在写得这么简略
% 之前转neurips删掉的oprimization guidance的ablation考不考虑再加上？
% 主表可以考虑旋转一下占一页来突出？
% gurobi版本可补

\subsection{Setup}
\label{subsec:exp_setup}

\subsubsection{Benchmarks.}
We evaluate our method on four standard IP benchmarks established by~\citet{gasse2019exact}: set covering (SC)~\citep{balas2009set}, maximum independent set (IS)~\citep{bergman2016decision}, combinatorial auction (CA)~\citep{leyton2000towards}, and capacitated facility location (CF)~\citep{cornuejols1991comparison}.
These datasets encompass diverse problem structures and are widely adopted as standard benchmarks for learning-based solvers~\citep{hangnn,huang2024contrastive,zeng2024effective,liuapollo}.
\dsh{For each benchmark, we generate 10,000 training, 1,000 validation, and 1,000 test instances, together with 1,000 larger-scale transfer instances to assess scalability performance.}
Further details are provided in Appendix~\ref{apd:benchmark}.

\subsubsection{Baselines.}
We compare D-Mapper against three leading learning-based methods:
(1) Neural Diving (ND)~\citep{nair2020solving}, a pioneering framework for partial assignment generation;
(2) Predict-and-Search (PS)~\citep{hangnn}, which refines predictions via trust-region search; and
(3) IP-Guided DDIM (IP-DDIM)~\citep{zeng2024effective}, a state-of-the-art diffusion-based approach for solving IPs.
For fair comparison, all learning-based baselines are trained on the same dataset used for D-Mapper.
Additionally, we include the commercial solver Gurobi~\citep{gurobi}, the industry standard for mathematical programming.
We employ Gurobi in a specific \textit{Heuristic} mode, configured to prioritize aggressive primal heuristics. 
It serves as a strong non-learning baseline for generating high-quality feasible solutions with a runtime comparable to D-Mapper.
Additional details are provided in Appendix~\ref{apd:baseline}.

\subsubsection{Metrics.}
Following standard protocols~\citep{nair2020solving, zeng2024effective}, we evaluate solution quality in terms of feasibility and optimality.
We first run Gurobi in its exact \textit{Optimal} mode with a time limit of $100\,\mathrm{s}$ to obtain the optimal solution $\boldsymbol{x}^*$ and its objective value for each instance.
We report the feasible ratio, defined as the proportion of feasible solutions among all sampled solutions.
For feasible solutions $\boldsymbol{x}$, we report the objective value and the optimality gap with respect to the optimal solution $\boldsymbol{x}^*$, defined as $gap=\frac{|\boldsymbol{c}^\top\boldsymbol{x}-\boldsymbol{c}^\top\boldsymbol{x}^*|}{\max(|\boldsymbol{c}^\top\boldsymbol{x}|,|\boldsymbol{c}^\top\boldsymbol{x}^*|)}$.
To account for stochasticity, we generate five independent samples per instance and report the averaged results.

\subsubsection{Implementation Details.}
We set the total diffusion steps to $T = 1{,}000$ and use a linear noise schedule, where $\beta_t$ (see \Cref{eq:transition_matrix}) scales from $5 \times 10^{-5}$ to $1 \times 10^{-2}$.
During inference, our adaptive step jump mechanism (with $\epsilon_\rho = \epsilon_\pi=0.01$) dynamically skips redundant steps. 
All models are trained with Adam optimizer with an initial learning rate of $10^{-3}$ and a batch size of 64 for up to 800 epochs.
Experiments are conducted on an Intel Xeon Gold 6348 CPU and an NVIDIA Tesla V100S GPU.
Further details are provided in Appendix~\ref{apd:implement}.

\begin{sidewaystable}[p]
% \begin{table}[t]
\TABLE
{Main Results on Complete and Partial Solution Generation\label{tab:main}}
{\resizebox{\dimexpr\textheight-2cm\relax}{!}{%
\begin{tabular}{ll rrr rrr rrr rrr}
\toprule
 &
 &
\multicolumn{3}{c}{SC (min)} &
\multicolumn{3}{c}{IS (max)} &
\multicolumn{3}{c}{CA (max)} &
\multicolumn{3}{c}{CF (min)} \\ \cmidrule(lr){3-5}\cmidrule(lr){6-8}\cmidrule(lr){9-11}\cmidrule(lr){12-14}
Method & Type & \multicolumn{1}{c}{obj} & \multicolumn{1}{c}{gap} & \multicolumn{1}{c}{fea} & \multicolumn{1}{c}{obj} & \multicolumn{1}{c}{gap} & \multicolumn{1}{c}{fea} & \multicolumn{1}{c}{obj} & \multicolumn{1}{c}{gap} & \multicolumn{1}{c}{fea} & \multicolumn{1}{c}{obj} & \multicolumn{1}{c}{gap} & \multicolumn{1}{c}{fea} \\
\midrule

Gurobi ($100\,\mathrm{s}$) & Optimal 
& 106.7 & 0.0\% & 100.0\%
& 683.7 & 0.0\% & 100.0\%
& 35,318.0 & 0.0\% & 100.0\%
& 11,550.7 & 0.0\% & 100.0\% \\

\midrule

Gurobi & Heuristic
& 838.4 & 89.3\% & \textbf{100.0\%}
& 413.9 & 39.5\% & \textbf{100.0\%}
& \textbf{29,061.6} & \textbf{17.7\%} & \textbf{100.0\%}
& 50,089.2 & 76.9\% & \textbf{100.0\%} \\

% \midrule

ND & Complete
& 4,013.5 & 98.3\% & 0.4\%
& \multicolumn{1}{c}{---} & \multicolumn{1}{c}{---} & 0.0\%
& \multicolumn{1}{c}{---} & \multicolumn{1}{c}{---} & 0.0\%
& \multicolumn{1}{c}{---} & \multicolumn{1}{c}{---} & 0.0\% \\

IP-DDIM & Complete
& 599.2 & 79.0\% & \textbf{100.0\%}
& 141.1 & 79.4\% & 98.4\%
& 8,691.0 & 74.6\% & \textbf{100.0\%}
& 57,047.6 & 79.7\% & 51.4\% \\

D-Mapper & Complete
& \textbf{167.2} & \textbf{36.2\%} & \textbf{100.0\%} 
& \textbf{655.5} & \textbf{4.1\%} & \textbf{100.0\%} 
& 15,717.3 & 55.5\% & \textbf{100.0\%} 
& \textbf{33,430.7} & \textbf{65.1\%} & 91.4\% \\

\midrule

ND & Partial
& 666.2 & 83.8\% & \textbf{100.0\%}
& 666.4 & 2.5\% & 89.6\%
& 32,654.4 & 7.7\% & 75.0\%
& 13,782.8 & 16.2\% & 97.2\% \\

PS & Partial
& 512.1 & 79.2\% & \textbf{100.0\%}
& 663.6 & 2.9\% & \textbf{100.0\%}
& 32,516.8 & 8.1\% & 73.0\%
& 22,568.6 & 48.6\% & \textbf{100.0\%} \\

IP-DDIM & Partial
& 186.2 & 40.8\% & \textbf{100.0\%}
& 599.0 & 12.4\% & 99.6\%
& 32,785.6 & 7.2\% & \textbf{100.0\%}
& 18,051.6 & 35.8\% & 99.2\% \\

D-Mapper & Partial (R)
& 117.9 & 1.0\% & \textbf{100.0\%} 
& 668.1 & 2.3\% & \textbf{100.0\%} 
& 33,259.1 & 5.8\% & \textbf{100.0\%} 
& 13,612.7 & 14.9\% & \textbf{100.0\%} \\

D-Mapper & Partial (M)
& \textbf{107.1} & \textbf{0.0\%} & \textbf{100.0\%}
& \textbf{678.9} & \textbf{0.7\%} & \textbf{100.0\%}
& \textbf{34,856.6} & \textbf{1.3\%} & \textbf{100.0\%}
& \textbf{11,553.4} & \textbf{0.0\%} & \textbf{100.0\%} \\

\midrule

ND + Mapper & Partial (M)
& 155.2 & 30.8\% & \textbf{100.0\%}
& 678.6 & 0.7\% & \textbf{100.0\%}
& 34,785.2 & 1.5\% & \textbf{100.0\%}
& 11,554.1 & 0.0\% & \textbf{100.0\%} \\

IP-DDIM + Mapper & Partial (M)
& 107.2 & 0.1\% & \textbf{100.0\%}
& 678.3 & 0.8\% & \textbf{100.0\%}
& 34,820.8 & 1.4\% & \textbf{100.0\%}
& 11,556.5 & 0.1\% & \textbf{100.0\%} \\

\bottomrule
\end{tabular}}}{
Average objective (obj), optimality gap (gap), and feasible ratio (fea) over 1,000 test instances.
Gurobi \textit{Optimal}/\textit{Heuristic} denote its exact/heuristic search modes.
\textit{Complete} implies direct solution generation; \textit{Partial} fixes a variable subset and solves the rest with Gurobi.
``(R)'' and ``(M)'' indicate random and mapper-guided variable selection, respectively (unmarked methods use their default strategies).
Best results are shown in \textbf{bold}.
}
\end{sidewaystable}

\subsection{Evaluation of Complete Solutions}
\label{section:exp-complete}

We first evaluate D-Mapper's capability to generate complete solutions, treating the inference output as the final assignment for all variables.
The quantitative results are summarized in \Cref{tab:main}.
To the best of our knowledge, IP-DDIM is the only end-to-end approach for this task and thus serves as our primary baseline.
Note that ND and PS are originally designed for partial assignment generation. 
Since they share an identical value prediction backbone and differ only in variable \textit{selection} (which is inapplicable in the complete setting), we report ND as the representative baseline for this class of methods.

\subsubsection{Solution Quality.}
D-Mapper consistently outperforms the learning-based baselines, producing solutions with substantially better objective values and smaller optimality gaps across all benchmarks.
While ND struggles with constraint satisfaction, D-Mapper maintains high feasibility ratios.
Compared to the state-of-the-art diffusion baseline IP-DDIM, D-Mapper reduces the average optimality gap by an absolute 38.0\% (ranging from 14.6\% to 75.3\%).
Remarkably, even against Gurobi's \textit{Heuristic} mode, which leverages sophisticated human-designed rules, D-Mapper remains highly competitive.
It achieves superior objectives on most benchmarks (SC, IS, and CF) with comparable feasibility.

\begin{figure}
   \FIGURE
    {\includegraphics[width=\linewidth]{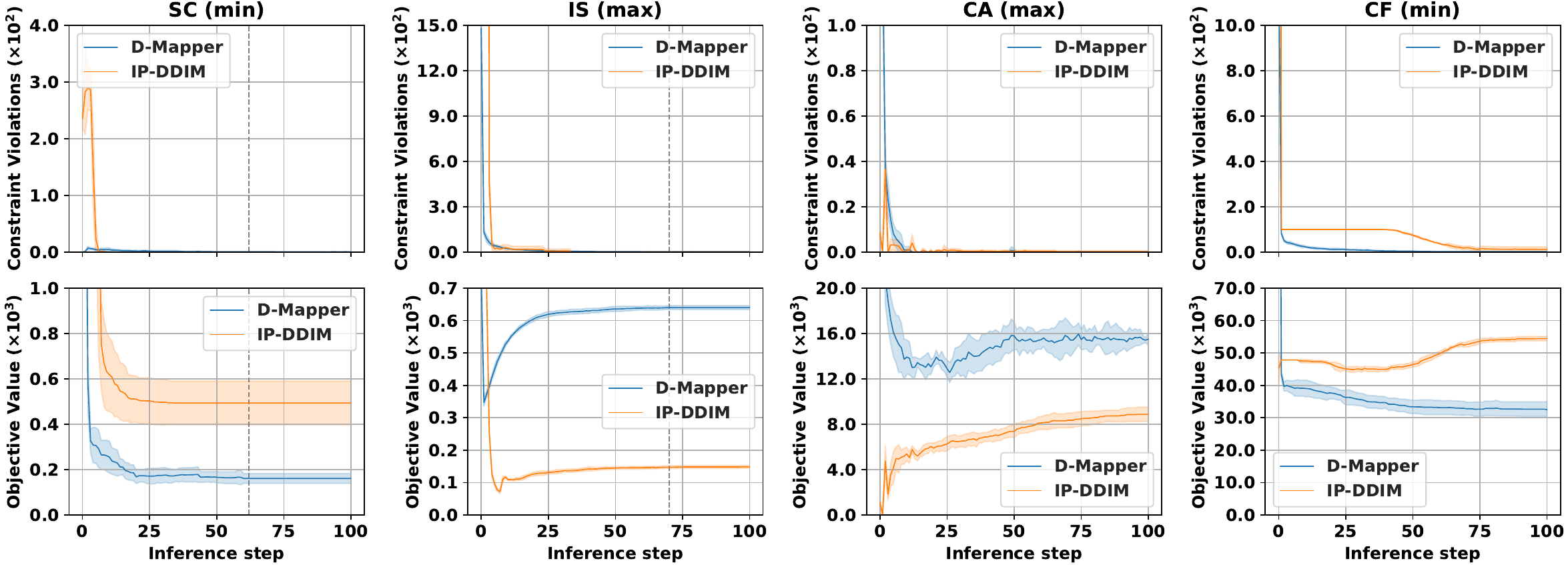}}
    {Inference Dynamics of D-Mapper vs. IP-DDIM.\label{fig:main_results}}
    {
    Evolution of constraint violations and objectives over the first 100 diffusion steps (one instance per benchmark).
    Solid lines and shaded regions show the mean and min--max range over five seeds.
    Vertical dashed lines mark D-Mapper's average adaptive termination points on SC and IS.}
\end{figure}

\subsubsection{Inference Dynamics and Runtime Analysis.}

\Cref{fig:main_results} visualizes the evolution of constraint violations and objective values.
Comparison with IP-DDIM reveals a distinct performance gap: despite utilizing guidance, IP-DDIM relies on a continuous latent space, which necessitates error-prone rounding projections.
Moreover, it follows a fixed-step schedule (100 steps).
In contrast, D-Mapper operates in the native discrete domain.
It also utilizes the mapper to accurately assesses assignment quality and synchronize the schedule to effectively guide the diffusion process.
As a result, D-Mapper consistently maintains significantly lower constraint violations and superior objective values throughout the entire inference process.

For runtime analysis, the substantial performance leap is achieved with a comparable per-iteration cost ($9.7\,\mathrm{ms}$ for D-Mapper vs. $9.3\,\mathrm{ms}$ for IP-DDIM).
As D-Mapper employs an \textit{adaptive step jump} mechanism rather than a rigid 100-step schedule, the actual iteration count varies based on the problem structure, ranging from $\sim$60 steps for SC to $\sim$140 for CA.
This yields an average total inference time of $1.12\,\mathrm{s}$ (compared with $0.93\,\mathrm{s}$ for IP-DDIM), a slight overhead that is a highly worthwhile trade-off for the substantial improvements in solution quality.

% Compared to IP-DDIM, D-Mapper consistently maintains significantly lower constraint violations and superior objective values throughout the entire inference process.
% This distinct performance advantage stems directly from our mapper, which accurately assesses assignment quality to effectively guide the diffusion process.
% For runtime analysis, both methods share comparable per-iteration costs ($9.7\,\mathrm{ms}$ for D-Mapper versus $9.3\,\mathrm{ms}$ for IP-DDIM).
% However, D-Mapper utilizes an \textit{adaptive step jump} rather than a rigid 100-step schedule, leading to flexible iteration counts ($\sim 60$ steps for SC to $\sim 140$ for CA).
% This results in an average total inference time of $1.12\,\mathrm{s}$ (versus $0.93\,\mathrm{s}$ for IP-DDIM), a slight overhead that is a highly worthwhile trade-off for the substantial improvements in solution quality.

\subsection{Evaluation of Partial Assignments}

Partial assignments are evaluated by solving the induced subproblems with Gurobi in \textit{Optimal} mode.
The results are summarized in \Cref{tab:main}.
To ensure a fair comparison, we maintain a consistent fraction of fixed variables across all methods.
For ND and PS, hyperparameters are calibrated to match this target fixing ratio while preserving strong performance (details in Appendix~\ref{apd:baseline}).
For IP-DDIM, which lacks an intrinsic reliability metric, we determine the fixed variables via random selection (following the original paper).
For D-Mapper, we evaluate two variable selection strategies: 
(1) Random Selection, the default strategy for IP-DDIM and a baseline for D-Mapper; and (2) Mapper-Guided Selection, which fixes variables with the \textit{lowest} predicted corruption probabilities (i.e., highest confidence).

\subsubsection{Solution Quality.}
D-Mapper consistently outperforms all baselines across all benchmarks.
Notably, even the random variable selection strategy surpasses the second-best method IP-DDIM in all cases by an average absolute gap reduction of $18.5\%$.
This highlights that the raw assignment patterns generated by D-Mapper are intrinsically of higher quality, providing a robust foundation for partial fixing.
Moreover, applying the mapper-guided strategy further elevates performance to near-optimality, maintaining gaps below $1.3\%$.
Most remarkably, it reduces the optimality gap to \textbf{0.0\%} on SC and CF, outperforming the nearest competitor by a substantial absolute reduction of up to $40.8\%$.
This confirms that the mapper effectively identifies reliable assignment patterns, enabling the downstream solver to reach high-quality solutions.

\subsubsection{Effect of Mapper-Guided Selection.}
To further evaluate the transferability of our selection mechanism, we replace the default strategies in ND and IP-DDIM with our mapper-guided approach. 
This integration yields pronounced performance enhancements, achieving average absolute gap reductions of 19.3\% and 23.5\%, respectively. 
Notably, it enables these baselines to reach near-optimal solutions despite the lower quality of their raw assignments. 
These findings validate the mapper as a robust, model-agnostic module that consistently identifies the most reliable variables, independent of the underlying initial predictions.

\subsection{Ablation Study}

\begin{table}
\TABLE
{Ablation Study of Mapper Mechanisms\label{tab:ablation_mapper}}
{\resizebox{\linewidth}{!}{%
\begin{tabular}{l rrr rrr rrr rrr}
\toprule
 &
\multicolumn{3}{c}{SC (min)} &
\multicolumn{3}{c}{IS (max)} &
\multicolumn{3}{c}{CA (max)} &
\multicolumn{3}{c}{CF (min)} \\ \cmidrule(lr){2-4}\cmidrule(lr){5-7}\cmidrule(lr){8-10}\cmidrule(lr){11-13}
Mapper mechanism & \multicolumn{1}{c}{obj} & \multicolumn{1}{c}{gap} & \multicolumn{1}{c}{fea} & \multicolumn{1}{c}{obj} & \multicolumn{1}{c}{gap} & \multicolumn{1}{c}{fea} & \multicolumn{1}{c}{obj} & \multicolumn{1}{c}{gap} & \multicolumn{1}{c}{fea} & \multicolumn{1}{c}{obj} & \multicolumn{1}{c}{gap} & \multicolumn{1}{c}{fea} \\
\midrule

Without mapper
& 484.2 & 73.5\% & \textbf{100.0\%}
& 221.6 & 67.6\% & \textbf{100.0\%} 
& 9,370.8 & 73.4\% & \textbf{100.0\%} 
& 48,208.2 & 76.1\% & 91.0\% \\

% D-Mapper w/o Mask
Jump Only 
& 293.9 & 62.8\% & \textbf{100.0\%}
& 318.4 & 53.5\% & 99.8\%
& 11,343.7 & 68.1\% & \textbf{100.0\%}
& 42,043.6 & 72.4\% & 90.6\% \\

% D-Mapper w/o Jump
Mask Only 
& 184.2 & 43.6\% & 15.2\%
& 654.6 & 4.3\% & 76.0\%
& 15,369.7 & 56.5\% & 81.2\%
& 35,361.8 & 67.3\% & 28.4\% \\

D-Mapper
& \textbf{167.2} & \textbf{36.2\%} & \textbf{100.0\%}
& \textbf{655.5} & \textbf{4.1\%} & \textbf{100.0\%}
& \textbf{15,717.3} & \textbf{55.5\%} & \textbf{100.0\%}
& \textbf{33,430.7} & \textbf{65.1\%} & \textbf{91.4\%} \\

\bottomrule
\end{tabular}}}{\textit{Jump Only} and \textit{Mask Only} isolate the adaptive step jump and masked denoising mechanisms, respectively.
Best results are shown in \textbf{bold}.}
\end{table}

We evaluate the contributions of each mapper mechanism (\Cref{tab:ablation_mapper}).
The performance of \textit{Jump Only} indicates that trajectory recalibration is essential for restoring valid dynamics, reducing the average absolute gap by $8.5\%$ while preserving feasibility.
Conversely, while \textit{Mask Only} yields superior objective values by preserving global structure ($29.7\%$ average gap reduction), the desynchronization between the sample's actual noise level and the fixed diffusion schedule causes severe feasibility breakdowns (dropping to $15.2\%$ on SC and $28.4\%$ on CF).
By integrating both, D-Mapper ensures robust convergence to high-quality feasible solutions.

\subsection{Scalability Performance}

\dsh{In practice, generalization across problem scales is essential for the broader applicability of trained models.
We therefore evaluate each method on larger-scale transfer instances of the benchmarks, generating solutions without retraining.}

\dsh{As shown in \Cref{tab:scalability}, D-Mapper remains effective under this transfer setting and maintains a clear advantage over the baselines.
For complete solution generation, it continues to deliver better results than the other learning-based approaches and outperform Gurobi's \textit{Heuristic} mode in most cases.
For partial solution generation, D-Mapper with mapper-guided variable selection maintains a low average optimality gap of $3.2\%$ across the benchmarks, substantially outperforming the other methods.
These results validate the ability of D-Mapper to preserve useful patterns as problem scale varies.}

\begin{sidewaystable}[p]
% \begin{table}[t]
\TABLE
{Generalization Results on Larger-Scale Transfer Instances\label{tab:scalability}}
{\resizebox{\dimexpr\textheight-2cm\relax}{!}{%
\begin{tabular}{ll rrr rrr rrr rrr}
\toprule
 &
 &
\multicolumn{3}{c}{SC (min)} &
\multicolumn{3}{c}{IS (max)} &
\multicolumn{3}{c}{CA (max)} &
\multicolumn{3}{c}{CF (min)} \\ \cmidrule(lr){3-5}\cmidrule(lr){6-8}\cmidrule(lr){9-11}\cmidrule(lr){12-14}
Method & Type & \multicolumn{1}{c}{obj} & \multicolumn{1}{c}{gap} & \multicolumn{1}{c}{fea} & \multicolumn{1}{c}{obj} & \multicolumn{1}{c}{gap} & \multicolumn{1}{c}{fea} & \multicolumn{1}{c}{obj} & \multicolumn{1}{c}{gap} & \multicolumn{1}{c}{fea} & \multicolumn{1}{c}{obj} & \multicolumn{1}{c}{gap} & \multicolumn{1}{c}{fea} \\
\midrule

Gurobi ($100\,\mathrm{s}$) & Optimal 
& 76.8 & 0.0\% & 100.0\%
& 913.3 & 0.0\% & 100.0\%
& 38,465.8 & 0.0\% & 100.0\%
& 13,288.5 & 0.0\% & 100.0\% \\

\midrule

Gurobi & Heuristic
& 2,337.7 & 96.7\% & \textbf{100.0\%}
& 552.5 & 39.5\% & \textbf{100.0\%}
& \textbf{20,691.5} & \textbf{45.8\%} & \textbf{100.0\%}
& 59,307.6 & 78.6\% & \textbf{100.0\%} \\

ND & Complete
& 5,048.6 & 98.6\% & 0.1\%
& \multicolumn{1}{c}{---} & \multicolumn{1}{c}{---} & 0.0\%
& \multicolumn{1}{c}{---} & \multicolumn{1}{c}{---} & 0.0\%
& \multicolumn{1}{c}{---} & \multicolumn{1}{c}{---} & 0.0\% \\

IP-DDIM & Complete
& 586.3 & 86.4\% & \textbf{100.0\%}
& 241.6 & 73.6\% & 98.6\%
& 7,688.3 & 80.3\% & \textbf{100.0\%}
& 64,839.1 & 80.5\% & 37.1\% \\

D-Mapper & Complete
& \textbf{143.0} & \textbf{45.4\%} & \textbf{100.0\%}
& \textbf{790.8} & \textbf{13.4\%} & \textbf{100.0\%}
& 15,846.1 & 59.2\% & \textbf{100.0\%}
& \textbf{39,247.9} & \textbf{66.3\%} & 88.6\% \\

\midrule

ND & Partial
& 956.8 & 91.9\% & \textbf{100.0\%}
& 791.2 & 13.3\% & 81.5\%
& 24,110.8 & 37.3\% & 71.8\%
& 19,385.3 & 30.6\% & 82.4\% \\

PS & Partial
& 964.9 & 92.1\% & \textbf{100.0\%}
& 796.8 & 12.8\% & 99.6\%
& 22,578.4 & 40.8\% & 70.2\%
& 28,452.3 & 54.8\% & 94.7\% \\

IP-DDIM & Partial
& 180.8 & 56.4\% & \textbf{100.0\%}
& 805.7 & 11.7\% & 99.8\%
& 29,046.1 & 24.7\% & \textbf{100.0\%}
& 24,522.5 & 44.8\% & 95.1\% \\

D-Mapper & Partial (R)
& 91.8 & 16.1\% & \textbf{100.0\%}
& 816.1 & 10.5\% & \textbf{100.0\%}
& 31,751.7 & 16.8\% & \textbf{100.0\%}
& 17,141.7 & 22.1\% & 99.4\% \\

D-Mapper & Partial (M)
& \textbf{77.2} & \textbf{0.4\%} & \textbf{100.0\%}
& \textbf{870.7} & \textbf{4.6\%} & \textbf{100.0\%}
& \textbf{36,823.9} & \textbf{4.1\%} & \textbf{100.0\%}
& \textbf{13,825.9} & \textbf{3.6\%} & \textbf{100.0\%} \\

\bottomrule
\end{tabular}}}{
Average objective (obj), optimality gap (gap), and feasible ratio (fea) over 1,000 transfer instances.
Gurobi \textit{Optimal}/\textit{Heuristic} denote its exact/heuristic search modes.
\textit{Complete} implies direct solution generation; \textit{Partial} fixes a variable subset and solves the rest with Gurobi.
``(R)'' and ``(M)'' indicate random and mapper-guided variable selection, respectively (unmarked methods use their default strategies).
Best results are shown in \textbf{bold}.
}
\end{sidewaystable}

\section{Conclusion}
\label{sec:conclusion}

In this paper, we proposed D-Mapper, a discrete diffusion framework designed to align the assignment space and the optimization space for IP solution generation.
By injecting explicit optimization guidance and employing a mapper module to adaptively regulate the denoising scope and schedule, D-Mapper effectively bridges the gap between generative modeling and optimization requirements.
Extensive experiments demonstrate that our framework significantly outperforms baselines, delivering superior solution quality across diverse IP benchmarks.
\dsh{The mapper also demonstrates the ability to identify reliable variables to fix
for partial assignments across different prediction models.}

While D-Mapper achieves state-of-the-art end-to-end IP solving, it still requires external solvers to complete partial assignments to reach near-optimal performance.
This reliance on solvers remains a universal challenge for all learning-based IP solvers.
Additionally, the prevailing supervised paradigms are fundamentally constrained by expensive offline labels from solvers like Gurobi.
Future work includes reducing the reliance on external solvers in training and inference (e.g., via unsupervised learning).

\clearpage
\bibliographystyle{plainnat}
\bibliography{main}

\clearpage
\appendix
\crefalias{section}{appendix}
\crefalias{subsection}{appendix}
\numberwithin{equation}{section}
\numberwithin{table}{section}
\numberwithin{figure}{section}
\numberwithin{algorithm}{section}

\section{Benchmarks}
\label{apd:benchmark}

\subsection{Mathematical Formulations and Optimal Assignment Patterns}
\label{apd:benchmark_math}
\paragraph{Set Covering.}
Given a universal set containing elements $1, 2, \ldots, m$, and a collection $\mathcal{S}$ of subsets whose union equals the universal set.
Let each subset $s \in \mathcal{S}$ be associated with a positive cost $c_s$, and let $x_s$ be a binary variable indicating whether set $s$ is selected. The IP formulation for the set covering problem is:
\begin{equation}
    \begin{aligned}
        \text{minimize} & \quad \sum_{s \in \mathcal{S}} c_s x_s \\
        \text{subject to} & \quad \sum_{s : e \in s} x_s \geq 1, \quad e = 1, \ldots, m, \\
        & \quad x_s \in \{0, 1\}, \quad \forall s \in \mathcal{S}.
    \end{aligned}
\end{equation}

Optimal solutions to this problem are characterized by extreme sparsity and structural delicacy, activating only the precise, minimal set of variables required to satisfy tight coverage constraints, which creates a rigid combinatorial backbone where the selection of subsets is highly specific, leaving no room for redundancy or substitution.

\paragraph{Maximum Independent Set.}
Given a graph $\mathcal{G}$ whose vertex set is $V$, and a collection $\mathcal{C}$ of cliques whose union covers all the edges of $\mathcal{G}$.
Let $x_v$ denote whether to choose vertex $v$ from $V$, the IP formulation of the maximum independent set problem is:
\begin{equation}
    \begin{aligned}
        \text{maximize} \quad & \sum_{v \in V} x_v \\
        \text{subject to} \quad & \sum_{v \in C} x_v \leq 1, \quad \forall C \in \mathcal{C}, \\
        & x_v \in \{0, 1\}, \quad \forall v \in V.
    \end{aligned}
\end{equation}

The problem seeks a maximally dense configuration of the vertices that do not share any cliques, but the graph connectivity creates difficulty for the solving.
A precise global arrangement is required to balance the local conflicts against the optimization target, and the sparsity of the optimal solution is directly governed by the graph's density.

\paragraph{Combinatorial Auction.}
Given a set of $m$ items and a set of $n$ bids, where each bid $j$ specifies a subset of items $\mathcal{B}_j$ and an bidding price $p_j$.
Let $x_j$ denote whether to choose bid $\mathcal{B}_j$, the IP formulation of the combinatorial auction problem is:
\begin{equation}
    \begin{aligned}
        \text{maximize} & \quad \sum_{j=1}^n p_j x_j \\
        \text{subject to} & \quad \sum_{j : i \in \mathcal{B}_j} x_j \leq 1, \quad i = 1, \ldots, m, \\
        & \quad x_j \in \{0, 1\}, \quad j = 1, \ldots, n.
    \end{aligned}
\end{equation}

The optimal solutions exhibit a heavily skewed binary distribution dominated by zeros, reflecting the high degree of conflict among competing bids. 
The solving necessitates a rigid, disjoint structure where bids are prioritized based on their value density relative to the items they consume.

\paragraph{Capacitated Facility Location.}
Given $n$ clients with demands $\{d_j\}_{j=1}^n$, and $m$ facilities with fixed operating costs $\{f_i\}_{i=1}^m$ and capacities $\{s_i\}_{i=1}^m$, let $c_{ij}$ denote the transportation cost between facility $i$ and client $j$.
Let $x_{ij}$ denote whether facility $i$ will supply client $j$'s demand, and $y_i$ denote whether to open facility $i$ for operation, the IP formulation of the capacitated facility location problem is:
\begin{equation}
    \begin{aligned}
        \text{minimize} \quad & \sum_{i=1}^m \sum_{j=1}^n c_{ij}x_{ij} + \sum_{i=1}^m f_i y_i \\
        \text{subject to} \quad & \sum_{j=1}^n d_j x_{ij} \leq s_i y_i, \quad i = 1, \ldots, m, \\
        & \sum_{i=1}^m x_{ij} \geq 1, \quad j = 1, \ldots, n, \\
        & x_{ij} \in \{0, 1\}, \quad \forall i, j, \\
        & y_i \in \{0, 1\}, \quad \forall i.
    \end{aligned}
\end{equation}

The optimal solutions exhibit a hierarchical block-sparse structure: the decision to open a facility ($y_i=1$) ``unlocks'' the related assignment variables $x_{ij}$, whereas closed facilities force them to zero. Inside these active blocks, the assignment matrix remains extremely sparse, as cost minimization typically restricts each client to a single facility, resulting in a precise, minimal set of non-zero links connecting supply to demand.

\subsection{Data Collection}
\label{apd:benchmark_collect}
The benchmark datasets are generated using the Ecole library~\citep{prouvost2020ecole}, with the instance sizes summarized in \Cref{tab:benchmark_sizes}.
Following~\citet{zeng2024effective}, for each training instance, we run Gurobi for $1{,}000\,\mathrm{s}$ to collect the top 500 solutions.

\begin{table}
\TABLE
{Instance Sizes of the Benchmarks \label{tab:benchmark_sizes}}
{\begin{tabular}{lrrrr}
    \toprule
    & \multicolumn{2}{c}{Train / Valid / Test}
    & \multicolumn{2}{c}{Transfer} \\
    \cmidrule(lr){2-3}\cmidrule(lr){4-5}
    Benchmark
    & \multicolumn{1}{c}{Constraints}
    & \multicolumn{1}{c}{Variables}
    & \multicolumn{1}{c}{Constraints}
    & \multicolumn{1}{c}{Variables} \\
    \midrule
    SC & 1,000 & 2,000
       & 1,500 & 3,000 \\
    IS & $\sim 6{,}400$ & 1,500
       & $\sim 8{,}500$ & 2,000  \\
    CA & $\sim 780$ & 1,500
       & $\sim 970$ & 2,500 \\
    CF & 5,051 & 5,050
       & 7,701 & 7,550 \\
    \bottomrule
\end{tabular}}
{}
\end{table}

\section{Baselines}
\label{apd:baseline}

\subsection{Neural Diving}
\label{apd:baseline_nd}
Neural Diving (ND)~\citep{nair2020solving} stands as a seminal contribution to learning-based solution generation for IPs. 
Given a graph-format IP instance $\mathcal{G}$, ND trains a model $p_{\theta}(\boldsymbol{x} \mid \mathcal{G})$ to approximate the conditional distribution of the solution $\boldsymbol{x}$ defined as
\begin{equation}
    \label{eq:ND_loss}
    p(\boldsymbol{x} \mid \mathcal{G})
    = \frac{\exp(-E(\boldsymbol{x} \mid \mathcal{G}))}
           {\sum_{\boldsymbol{x}' \in \mathcal{S}^\mathcal{G}} \exp(-E(\boldsymbol{x}' \mid \mathcal{G}))},
\end{equation}
where $\mathcal{S}^\mathcal{G}$ is a set of pre-collected feasible solutions.
Without loss of generality, assuming a minimization problem formulation, the energy function $E(\boldsymbol{x} \mid \mathcal{G})$ is defined as $\boldsymbol{c}^\top \boldsymbol{x}$ if $\boldsymbol{x}$ is feasible or $\infty$ otherwise.
ND assumes conditional independence among variables, i.e.,
\begin{equation}
    \label{eq:ND_independent}
    p_{\theta}(\boldsymbol{x} \mid \mathcal{G}) = \prod_{x_d \in \mathcal{I}} p_{\theta}(x_d \mid \mathcal{G}).
\end{equation}

They also introduce a SelectiveNet approach~\citep{Geifman2019SelectiveNetAD} to train an additional binary classifier that decides which variables to predict a value for and which to refrain from predicting, so their loss function is
\begin{equation} 
\mathcal{L}_{\text{selective}}(\theta, \boldsymbol{x}, \mathcal{G}) = \frac{-\sum_{d \in \mathcal{I}} \log p_\theta(x_d \mid \mathcal{G}) \cdot y_d}{\sum_{d \in \mathcal{I}} y_d} + \lambda \Psi\left(C - \frac{1}{|\mathcal{I}|}\sum_{d \in \mathcal{I}} y_d\right), \end{equation}
where $y_d \in \{0, 1\}$ decides whether variable $x_d$ should be predicted, $C$ is a coverage threshold, $\Psi$ is a quadratic penalty term and $\lambda$ is a weighting hyperparameter.

During inference, ND constructs partial assignments by fixing only the variables selected by the model, leaving the remaining variables to be resolved by an external solver (e.g., Gurobi) over a reduced search space.

In our experiments, $C$ is calibrated to maintain high feasibility of the solutions.
We set $C=0.2$ for the SC, IS, and CA datasets, and $C=0.1$ for CF.

\subsection{Predict-and-Search}
\label{apd:baseline_ps}
Predict and Search (PS)~\citep{hangnn} adopts the generative paradigm of Neural Diving but simplifies the architecture by omitting the SelectiveNet component.
Instead of learning a dynamic rejection policy, PS trains a standard probability model to rank variable likelihoods.
During inference, it constructs a reference solution by explicitly fixing the top-$k_0$ and top-$k_1$ most confident variables to $0$ and $1$, respectively.
This initialization serves as the anchor for a local search, where the solver explores a trust region constrained by a Hamming distance $\Delta$ from the reference assignment to find improved solutions.
In our experiments, the settings of $k_0$, $k_1$ and $\Delta$ are detailed in \Cref{tab:parameter_ps}.

\begin{table}
\TABLE
{PS Hyperparameters\label{tab:parameter_ps}}
{\begin{tabular}{lrrr}
\toprule
Benchmark & \multicolumn{1}{c}{$k_0$} & \multicolumn{1}{c}{$k_1$} & \multicolumn{1}{c}{$\Delta$} \\
\midrule
SC & 200 & 200 & 50 \\
IS & 150 & 150 & 10 \\
CA & 150 & 150 & 25 \\
CF & 252 & 253 & 50 \\
\bottomrule
\end{tabular}}
{}
\end{table}

\subsection{IP-Guided DDIM}
\label{apd:baseline_ddim}
IP-Guided DDIM (IP-DDIM)~\citep{zeng2024effective} uses contrastive learning to characterize the relationship between IP instances and their solutions, and learns latent embeddings for both of them.
The framework then employs a conditional diffusion model to learn the distribution of solution embeddings, which are subsequently projected back to the discrete domain.
During inference, it applies a guided sampling strategy to improve solution quality.
We utilize official codebase for this baseline with the default hyperparameter settings reported in the original publication~\citep{zeng2024effective}. 
We adopt the DDIM sampler as it demonstrated superior performance over the DDPM version both in the original paper and our validation experiments.

\subsection{Gurobi (Heuristic Mode)}
\label{apd:baseline_gurobi}
We configure the Gurobi solver~\citep{gurobi} to prioritize the rapid discovery of high-quality feasible solutions rather than proving optimality.
We establish this \textit{Heuristic} mode by setting the parameter \texttt{MIPFocus=1} and allocating a time limit of $100\,\mathrm{s}$.

\section{Implementation Details}
\label{apd:implement}

\subsection{Feature Description}
\label{apd:implement_feature}
To encode the graph-format IP instance $\mathcal{G} = (\mathcal{V}, \mathcal{E})$, we extract distinct feature sets for the variables, the constraints, the objective, and the edges.
Our feature extraction follows the protocol of~\citet{hangnn}, summarized in \Cref{tab:feature_description}.
All features are computationally lightweight, derived either directly from raw instance data or via elementary statistics.

\begin{table}
\TABLE
{Feature Description of the Instance Nodes and Edges\label{tab:feature_description}}
{\begin{tabular}{lll}
\toprule
Type & Name & Description \\ \midrule
\multirow{7}{*}{Variable}
& \texttt{o\_coef} & Coefficient in the objective. \\
& \texttt{avg\_c\_coeff} & Average coefficient in all constraints. \\
& \texttt{max\_c\_coeff} & Maximum coefficient in all constraints. \\
& \texttt{min\_c\_coeff} & Minimum coefficient in all constraints. \\
& \texttt{v\_deg} & Degree of the variable node. \\
& \texttt{pos\_emb} &
\begin{tabular}[l]{@{}l@{}}Binary encoding of the variable's appearance order \\
in the solution, used for highly symmetric problems. \end{tabular} \\ \midrule
\multirow{4}{*}{Constraint}
& \texttt{avg\_coeff} & Average coefficient of the constraint. \\
& \texttt{c\_deg} & Degree of the constraint node. \\
& \texttt{rhs} & Right-hand side value. \\
& \texttt{sense} & One-hot encoding of the constraint sense. \\ \midrule
Objective
& \texttt{const} & Constant feature with value 1. \\ \midrule
Edge & \texttt{e\_coeff} &
\begin{tabular}[l]{@{}l@{}}Objective coefficient for variable-objective edges and \\
constraint coefficient for variable-constraint edges. \end{tabular} \\ \bottomrule
\end{tabular}}
{}
\end{table}

\subsection{Network Architecture}
\label{apd:implement_network}
Consistent with the tripartite definition, the node set $\mathcal{V}$ is partitioned into variable nodes $\mathcal{V}_{v}$, constraint nodes $\mathcal{V}_{c}$, and the singular objective node $\mathcal{V}_{o}$.
We extend the bipartite message-passing framework of~\citet{gasse2019exact} to a tripartite structure to explicitly model the objective function.
Each graph convolution layer comprises three message-passing phases: (1) variables to constraints, (2) variables to objective, and (3) an aggregated update from both constraints and the objective back to the variables.

Let the input to the denoiser be $(t, \boldsymbol{x}_t, \mathcal{G})$.
We compute sinusoidal features for the time step $t$ following~\citet{vaswani2017attention} and concatenate the noisy variable values of $\boldsymbol{x}_t$ to the initial variable features.
Raw features are first projected into a unified hidden dimension of 64 via separate two-layer MLPs, initializing the time embeddings $\mathbf{t}$, edge embeddings $\mathbf{e}_{(\cdot)}$, and node hidden states $\mathbf{h}^{(c)}$, $\mathbf{h}^{(o)}$, $\mathbf{h}^{(v)}$.
We perform message passing using a residual update scheme with mean aggregation to fuse information from the heterogeneous neighborhood.
The layer-wise update rules for constraints, the objective, and variables are defined as:
\begin{equation}
\begin{aligned}
\mathbf{h}_i^{(c)} &\leftarrow \mathbf{h}_i^{(c)} + \text{MLP}_{\mathcal{C}}\left(\text{Concat}(\mathbf{h}_i^{(c)}, \mathbf{t}, \frac{1}{|\mathcal{N}_i^{(v)}|} \sum_{j \in \mathcal{N}_i^{(v)}} \mathbf{h}_j^{(v)} \odot \mathbf{e}_{ij}) \right), \\
\mathbf{h}^{(o)} &\leftarrow \mathbf{h}^{(o)} + \text{MLP}_{\mathcal{O}}\left( \text{Concat}(\mathbf{h}^{(o)}, \mathbf{t}, \frac{1}{|\mathcal{N}^{(v)}|} \sum_{j \in \mathcal{N}^{(v)}} \mathbf{h}_j^{(v)} \odot \mathbf{e}_{oj}) \right), \\
\mathbf{h}_j^{(v)} &\leftarrow \mathbf{h}_j^{(v)} + \text{MLP}_{\mathcal{V}}\left( \text{Concat}(\mathbf{h}_j^{(v)}, \mathbf{t}, \frac{1}{|\mathcal{N}_j^{(c)}| + 1} \left[ \sum_{i \in \mathcal{N}_j^{(c)}} \mathbf{h}_i^{(c)} \odot \mathbf{e}_{ij} + \mathbf{h}^{(o)} \odot \mathbf{e}_{oj} \right]) \right)
\end{aligned}
\end{equation}
where $\text{Concat}$ denotes the concatenation operation, $\mathcal{N}^{(\cdot)}$ denotes the set of immediate neighbors within the tripartite graph structure, and $i, j$ denote constraint and variable indices, respectively.
All $\text{MLP}_{(\cdot)}$ modules are two-layer MLPs with ReLU activations.
The network consists of 2 message passing layers.
Finally, the updated variable embeddings are projected through a task-specific two-layer MLP head.
For the denoiser, this projection outputs the logits of the categorical distribution $\tilde{p}_\theta(\boldsymbol{x}_0 \mid \boldsymbol{x}_t, \mathcal{G})$, which are subsequently normalized using a Softmax operation during loss computation and inference.    
The mapper shares the same backbone architecture but excludes the diffusion time-step input and employs a separate two-layer MLP head with an output dimension of one per variable, producing the logits of the corruption probabilities $\boldsymbol{\rho}_t$.
These logits are transformed into probabilities using a Sigmoid function.

\subsection{Parameter Settings}
\label{apd:implement_parameter}

During inference, the gradient terms are normalized to ensure numerical stability: the feasibility metric is normalized by the number of constraints, and the optimality metric is normalized by the sum of absolute values of the objective coefficients.
The specific guidance scale $s$ and the weighting coefficients $\alpha$ for each benchmark are summarized in \Cref{tab:parameter_dmapper}.

\begin{table}
\TABLE
{D-Mapper Guidance Parameters\label{tab:parameter_dmapper}}
{\begin{tabular}{lrr}
\toprule
Benchmark & \multicolumn{1}{c}{$s$} & \multicolumn{1}{c}{$\alpha$} \\
\midrule
SC & 150,000 & 0.5 \\
IS & 150,000 & 0.9 \\
CA & 100,000 & 0.5 \\
CF & 100,000 & 0.9 \\
\bottomrule
\end{tabular}}
{}
\end{table}

\section{Sensitivity Analysis}
\label{apd:sensitivity}

\dsh{We examine the sensitivity of D-Mapper.
We vary the guidance scale $s$, the trade-off parameter $\alpha$ between feasibility and optimality, and the early stopping thresholds $\epsilon_\rho$ and $\epsilon_\pi$ for the SC benchmark.
Each parameter group is varied while the remaining parameters are held at their default values.
\Cref{tab:sensitivity} reports the results, with default parameter values shown in bold.
Performance remains stable across the tested settings, supporting the robustness of D-Mapper.}

\begin{table}[t]
\TABLE
{Sensitivity of D-Mapper to Inference Parameters on SC\label{tab:sensitivity}}
{\begin{tabular}{lrrrr}
\toprule
Parameter & \multicolumn{1}{c}{Value}
& \multicolumn{1}{c}{obj}
& \multicolumn{1}{c}{gap}
& \multicolumn{1}{c}{fea} \\
\midrule
Guidance scale $s$
& \textbf{150,000} & 167.2 & 36.2\% & 100.0\% \\
& 100,000 & 169.4 & 36.8\% & 100.0\% \\
& 200,000 & 172.3 & 37.6\% & 100.0\% \\
\midrule
Trade-off parameter $\alpha$
& \textbf{0.5} & 167.2 & 36.2\% & 100.0\% \\
& 0.3 & 171.1 & 37.4\% & 100.0\% \\
& 0.7 & 165.1 & 35.3\% & 100.0\% \\
\midrule
Stopping thresholds $\epsilon_\rho=\epsilon_\pi$
& \textbf{0.01} & 167.2 & 36.2\% & 100.0\% \\
& 0.005 & 166.9 & 35.8\% & 100.0\% \\
& 0.05 & 169.4 & 36.9\% & 100.0\% \\
\bottomrule
\end{tabular}}
{Average objective (obj), optimality gap (gap), and feasible ratio (fea) on the SC benchmark.
Bold values indicate the default parameter settings.}
\end{table}

\end{document}